\documentclass[letterpaper]{article} 
\usepackage{aaai2027}  
\usepackage[hyphens]{url}  
\usepackage{graphicx} 
\usepackage{natbib}  
\usepackage{caption} 
\usepackage{booktabs}
\usepackage{amsmath}
\usepackage{amssymb}
\usepackage{xcolor}
\newcommand{\rev}[1]{\textcolor{black}{#1}}
\newcommand{\nImg}{327}
\newcommand{\nPts}{1305}
\newcommand{\nPairs}{851}

\newcommand{\rhoCamQwenTwoFive}{0.51}
\newcommand{\accCamQwenTwoFiveOne}{29.0}

\newcommand{\ratCamQwenTwoFiveThree}{0.31}

\newcommand{\bLenQwenTwoFive}{\ensuremath{-}0.87}

\newcommand{\accCamQwenThreeFourOne}{65.0}

\newcommand{\accCamQwenThreeFourThree}{18.2}

\newcommand{\ratCamQwenThreeEightThree}{0.88}

\newcommand{\rhoCamQwenThreeThirty}{0.86}

\newcommand{\bLenQwenThreeThirty}{0.34}

\newcommand{\accCamQwenThreeFiveOne}{68.8}

\newcommand{\accCamQwenThreeFiveThree}{32.5}

\newcommand{\bLenQwenThreeFive}{0.46}

\newcommand{\ratCamGemmaThree}{0.54}

\newcommand{\ordGemmaOne}{71.4}

\newcommand{\ordTextGemma}{59.8}

\newcommand{\terLow}{2.1}
\newcommand{\terHigh}{3.2}
\newcommand{\bCamNearQwenTwoFive}{\ensuremath{-}1.40}

\newcommand{\bCamNearQwenThreeEight}{\ensuremath{-}0.05}

\newcommand{\validQwenThreeThirty}{86.0}
\newcommand{\bCamNearQwenThreeFive}{\ensuremath{-}0.19}
\newcommand{\bCamFarQwenThreeFive}{\ensuremath{-}0.42}

\newcommand{\validGemma}{85.2}

\newcommand{\shrinkMin}{51}
\newcommand{\shrinkMax}{89}

\newcommand{\validTextThreeQwenThreeThirty}{5.4}
\newcommand{\validTextThreeGemma}{23.2}
\newcommand{\pairMinPx}{18}
\newcommand{\pairMedPx}{101}
\newcommand{\pairMaxPx}{168}
\newcommand{\nQueries}{36{,}084}

\newcommand{\lensQwenThreeFour}{0.62}
\newcommand{\lensQwenThreeEight}{0.77}
\newcommand{\lensQwenThreeThirty}{0.22}
\newcommand{\lensQwenThreeFive}{0.25}
\newcommand{\lensGemma}{0.43}
\newcommand{\bCamMin}{\ensuremath{-}1.13}
\newcommand{\bCamMax}{\ensuremath{-}0.12}

\newcommand{\rhoCamMeanOne}{0.74}
\newcommand{\rhoCamMeanThree}{0.65}

\newcommand{\nRhoDropCam}{4}

\newcommand{\ordOneMean}{76.5}
\newcommand{\ordThreeMean}{74.8}
\newcommand{\ordTextMean}{72.4}

\newcommand{\remPhotoCamTwoAcc}{35.2}

\newcommand{\remPhotoCamThreeRatio}{0.58}
\newcommand{\remPhotoCamThreeAcc}{21.5}

\newcommand{\remPhotoLenThreeAcc}{22.6}

\newcommand{\remTextCamThreeRatio}{0.66}
\newcommand{\remTextCamThreeAcc}{15.3}

\newcommand{\remNativeCamThreeRatio}{0.51}

\newcommand{\remCanvasCamTwoAcc}{43.0}

\newcommand{\remCanvasCamThreeRatio}{0.64}
\newcommand{\remCanvasCamThreeAcc}{28.2}

\newcommand{\remCanvasLCamTwoAcc}{42.5}

\newcommand{\remCorrKnownCamThreeRatio}{0.96}
\newcommand{\remCorrKnownCamThreeAcc}{37.8}

\newcommand{\remCorrKnownLenThreeAcc}{27.2}

\newcommand{\remPhotoCamOneAcc}{55.1}
\newcommand{\remPhotoLenOneAcc}{28.1}
\newcommand{\reasonImg}{82}

\newcommand{\rsAccThreeQwenThreeEightDirect}{35.1}

\newcommand{\rsBetaQwenThreeEightDirect}{\ensuremath{-}0.14}

\newcommand{\rsBetaQwenThreeEightRef}{\ensuremath{-}0.36}
\newcommand{\rsValidQwenThreeEightRef}{68.3}

\newcommand{\rsAccThreeThink}{19.2}

\newcommand{\rsBetaThink}{\ensuremath{-}0.49}

\newcommand{\rsRhoQwenTwoFiveRef}{0.09}

\newcommand{\zdZDCamThreeQwenTwoFive}{29.9}

\newcommand{\zdBaseBcamQwenThreeFour}{\ensuremath{-}0.44}

\newcommand{\zdBaseCamThreeQwenThreeFour}{18.2}

\newcommand{\zdBaseNatThreeQwenThreeFour}{10.4}

\newcommand{\zdBaseResThreeQwenThreeFour}{49.8}

\newcommand{\zdZDBcamQwenThreeFour}{\ensuremath{-}0.07}

\newcommand{\zdZDCamThreeQwenThreeFour}{47.0}

\newcommand{\zdZDNatThreeQwenThreeFour}{46.4}

\newcommand{\zdZDCamThreeGemma}{36.3}

\newcommand{\zdMeanBaseLenThree}{22.6}
\newcommand{\zdMeanZDLenThree}{27.5}

\newcommand{\zdBcamZDMin}{\ensuremath{-}0.09}\newcommand{\zdBcamZDMax}{0.04}

\newcommand{\zdNimg}{174}

\makeatletter\let\inputrows\@@input\makeatother
\newcommand{\bcam}{\beta_{\mathrm{cam}}}
\newcommand{\blen}{\beta_{\mathrm{len}}}

\title{Does Zooming In Move the Camera?\\Testing the Focal-Length Invariance of Metric Spatial Answers in Vision-Language Models}

\author{
    Subrat Prasad Panda\textsuperscript{\rm 1}\equalcontrib,
    Ankit Singh\textsuperscript{\rm 2}\equalcontrib
}
\affiliations{
    \textsuperscript{\rm 1}CCDS, NTU, Singapore\\
    \textsuperscript{\rm 2}Technology Innovation Institute, UAE\\
    subratpr001@e.ntu.edu.sg, singh.ankit@cse.iitm.ac.in
}

\begin{document}

\maketitle

\begin{abstract}
Vision-language models (VLMs) are increasingly asked metric spatial questions, such as how far an object is from the camera or how far apart two objects are.
The correct answer is determined by the scene geometry and the camera pose, and is independent of the focal length.
Cropping an image and zooming the crop results in the image that the same camera would take with a proportionally longer focal length, apart from resolution, so metric quantities in the cropped region are invariant to the crop.
We exploit this invariance in a consistency test, \textit{the zoom test}, which needs no labels to measure the drift.
We mark points on indoor images with ground-truth depth, show a model the full image and zoomed crops of it, and measure how its answers change as the zoom increases.
We perform the zoom test on six open VLMs and show that all of them systematically underestimate the camera distance on zoomed crops, whereas the accuracy of their relative-depth judgments stays about the same.
Including the field of view in the prompt, showing the crop at the original focal length, and explicit reasoning do not remove the drift.
Post-hoc rescaling of the answer with the known zoom factor removes only part of it.
Since the zoom test needs no labels, it also suggests a simple fix: we fine-tune a model to give its own full-image answer on zoomed crops, with no distance labels as targets. For four of the six models, this zoom self-distillation removes most of the drift and raises the accuracy on zoomed images, without the zoom factor at test time. For the other two models, the drift goes away mainly because their answers on zoomed images become less varied.
\end{abstract}

\section{Introduction}

Vision-language models (VLMs) are increasingly used for quantitative spatial reasoning, such as estimating the metric distance (in meters) between an object and the camera, e.g., how far a chair is from the camera.
Spatial models and benchmarks such as SpatialVLM \cite{spatialvlm}, SpatialRGPT \cite{spatialrgpt}, Q-Spatial \cite{qspatial} and VSI-Bench \cite{vsibench} report such answers, and spatial VLMs serve as reward annotators \cite{spatialvlm,spatialrgpt} and manipulation policies \cite{spatialbot} for robots.
However, monocular metric distance estimation from a single image is ill-posed due to scale–focal ambiguity, since a given image size is consistent with either a nearby object captured with a short focal length or a distant object captured with a long one.
Metric depth estimators resolve this by using the camera intrinsics \cite{metric3d} or by predicting them \cite{unidepth,depthpro}, but VLMs are rarely tested on whether they account for the camera intrinsics at all.

In this work, we study a direct consequence of the pinhole camera model. If we crop a region of an image and enlarge it to the original size, we obtain, up to resolution, the image that a camera at the same position would take with an $s$ times longer focal length, where $s$ is the zoom factor.
Hence, the correct distance of every visible point from the camera and the correct distance between any two visible points do not change.
The zoomed image is a fragment of the original scene, and a model that gives different metric answers on the fragment and on the full image describes the same scene in two inconsistent ways. This makes zooming a useful probe, since it changes the image substantially while the true distances stay the same. 

\begin{figure*}[t]
\centering
\includegraphics[width=0.94\textwidth]{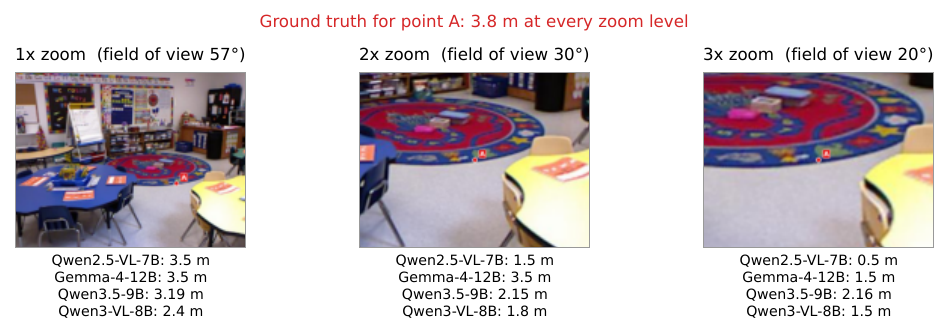}
\caption{The zoom test. The three images show the same image at 1$\times$, 2$\times$ and 3$\times$ zoom, as a camera at the same position with a longer focal length would take it, so the distance of point A from the camera is the same in all three. Below each image we list the answers of four VLMs to the question ``How far is point A from the camera in meters?''. Most answers shrink with the zoom.}
\label{fig:teaser}
\end{figure*}

To this end, we annotate points on the NYUv2 test set \cite{nyu}, which come with metric depth, show each point at four zoom factors between 1$\times$ and 3$\times$, and ask six open VLMs from two families about the distance of a point from the camera, the 3D distance between two points, and which of two points is closer (the ordinal question of relative depth).
We summarize the sensitivity of each metric answer by its zoom elasticity, i.e., the slope of the log answer against the log zoom factor, which is 0 for a consistent (zoom-invariant) model (Figure~\ref{fig:teaser}).
We found that every model underestimates the camera distances on zoomed images, a drift with elasticities between \bCamMax{} and \bCamMin{}, while its ordinal relative depth answers change marginally on average.
Providing camera information in the prompt or in the input does not remove the drift, and post-hoc rescaling requires the zoom scaling factor.
However, the zoom test also provides training targets for free, since a consistent model should give the same metric answer on every crop as it does on the full image. A brief round of fine-tuning on the model's own answers removes most of the drift for four of the six models.

\noindent
In summary, our key \textbf{contributions} are as follows:
\begin{itemize}
\item We propose \textit{the zoom test}, which compares a model's metric answers on an image and on enlarged crops of the same image, and the zoom elasticity, which summarizes the result in one number and needs no labels.
\item We evaluate six open VLMs and show that all of them report shorter camera distances on zoomed images, while the accuracy of their relative-depth answers stays similar. Their answers also imply different interpretations of the zoom, ranging from mostly a longer focal length to mostly a closer camera and a larger scene.
\item We show that providing camera information in the prompt, re-rendering of the crop, thinking and reasoning through reference objects do not give answers that are both accurate and consistent, and we propose zoom self-distillation, a fine-tuning without \textbf{distance labels} that removes most of the drift for four of the six models \textit{without knowing} the zoom scaling factor.
\end{itemize}

\section{Related Work}

\paragraph{Spatial reasoning in VLMs.}
Many benchmarks test 2D relations such as left and right \cite{whatsup} or compass directions \cite{spatialeval}, relative depth \cite{blink,cambrian}, 3D orientation and viewpoint \cite{3dsrbench,spatial457,viewspatial}, frames of reference \cite{comfort}, and several views or video frames \cite{vsibench,mindcube}. Few of them ask for metric answers \cite{vsibench}, which spatial training data \cite{spatialvlm,spatialrgpt,spatialbot} or reasoning through reference objects of known size \cite{qspatial} improve. VLMs also judge depth from image cues such as apparent size, even when these cues are wrong \cite{seeingdepth}. We add no new questions or labels, and only vary the framing of an image.

\paragraph{Metric depth and the camera.}
Depth estimators handle the ambiguity between focal length and distance by mapping every image to one canonical camera \cite{metric3d,metric3dv2}, by conditioning on the camera \cite{camconvs,zerodepth}, or by predicting it \cite{unidepth,depthpro}, and single-image calibration estimates the field of view from the image content \cite{holdgeoffroy,perspectivefields,geocalib}. DepthLM \cite{depthlm} trains a VLM for metric depth on images resized to one focal length, and Puffin \cite{puffin} trains a multimodal model to estimate the camera. These methods need depth or camera labels, while our fine-tuning needs neither.

\paragraph{Consistency of VLMs.}
Consistency tests compare answers across question formats \cite{conbench}, small pixel shifts \cite{vqastability} and frames of reference \cite{comfort}. In our test, the invariance follows from projective geometry \cite{hartley}, and the way the answers change shows how a model explains the zoomed view, much like the coupling of size and distance in human perception \cite{size-distance}. 
Our fine-tuning uses one view's answer as another's target, as in consistency and self-training for classification \cite{fixmatch,noisystudent} and detection \cite{singh2025dual}.


\section{The Zoom Test}

\subsection{Geometry of a Zoomed Crop}
Following the pinhole model \cite{hartley}, consider a camera with focal length $f$ (in pixels) and principal point $(c_x, c_y)$, i.e., the pixel where the optical axis meets the image. It maps a 3D point $(X, Y, Z)$ in camera coordinates to the pixel $u = fX/Z + c_x$, $v = fY/Z + c_y$, where $Z$ is the depth of the point and $\lVert(X,Y,Z)\rVert$ its distance from the camera center, which we call the \textbf{camera distance}.
We crop a window of size $W/s \times H/s$ with its corner at $(x_0, y_0)$ out of a $W \times H$ image and enlarge it by the factor $s$. A point then lands at $u' = s(u - x_0) = (sf)X/Z + s(c_x - x_0)$ and likewise for $v'$, which is the projection of the same point by a camera at the same position with focal length $sf$ and a shifted principal point.
Hence, the zoomed crop shows the unchanged scene from the unchanged camera center, and the camera distance of every point as well as the 3D distance between two points, which we call the \textbf{two-point distance}, are the same in the image and in every crop.
The crop differs from a real image with a longer focal length only in its lower resolution and in the shifted principal point, and from the full image in its narrower field of view, about $2\arctan(W/2sf)$, and in the content it leaves out.

In a pinhole camera, the size of an object in the image is proportional to the focal length and to the object's size, and inversely proportional to its distance from the camera.
An enlargement by $s$ can therefore come from any combination of a longer focal length, a larger scene and a closer camera whose factors multiply to $s$, which leads to the following four cases.
(1) If a model attributes the whole zoom to the focal length, which is the correct explanation, both the camera distances and the two-point distances stay constant.
(2) If it instead keeps the focal length fixed and assumes that the camera moved $s$ times closer, the camera distances shrink by $s$ while the two-point distances stay constant.
(3) If it keeps the focal length fixed and assumes that the scene is $s$ times larger, the two-point distances grow by $s$ while the camera distances stay constant.
(4) Finally, a scene scaled as a whole looks the same from a camera whose distance is scaled by the same factor. A model can therefore attribute the whole zoom correctly to the focal length and still shrink or grow the camera distances and the two-point distances together.
We measure which behavior a model shows through the zoom elasticity
\begin{equation}
\beta = \frac{\sum_{i}\sum_{s} \log s \,\log\!\big(a_i(s)/a_i(1)\big)}{\sum_{i}\sum_{s} (\log s)^2},
\label{eq:beta}
\end{equation}
i.e., the least-squares slope through the origin of the log ratio between the answer $a_i(s)$ on the crop with zoom factor $s$ and the answer $a_i(1)$ on the full image, pooled over all items $i$ and zoom factors $s \in \{1.5, 2, 3\}$.
We write $\bcam$ for the elasticity of the camera distance and $\blen$ for that of the two-point distance, so the four cases above correspond to $(\bcam, \blen) = (0, 0)$, $(-1, 0)$, $(0, +1)$ and, e.g., $(-1, -1)$. More generally, if a model attributes a factor $s^{\alpha}$ of the zoom to the focal length, the pinhole relation requires $\alpha + \blen - \bcam = 1$.
Hence, the focal exponent $\alpha = 1 - (\blen - \bcam)$ is the share of the zoom that a model's answers implicitly attribute to the focal length (or the \textbf{camera lens}). It is 0 for every fixed-focal-length explanation and 1 whenever the focal length explains the whole zoom, as in the \textit{correct explanation}. Note that $\beta$ does not depend on a global scale error, since a model that always answers twice the true value still has $\beta = 0$.

\begin{figure*}[t]
\centering
\includegraphics[width=0.90\textwidth]{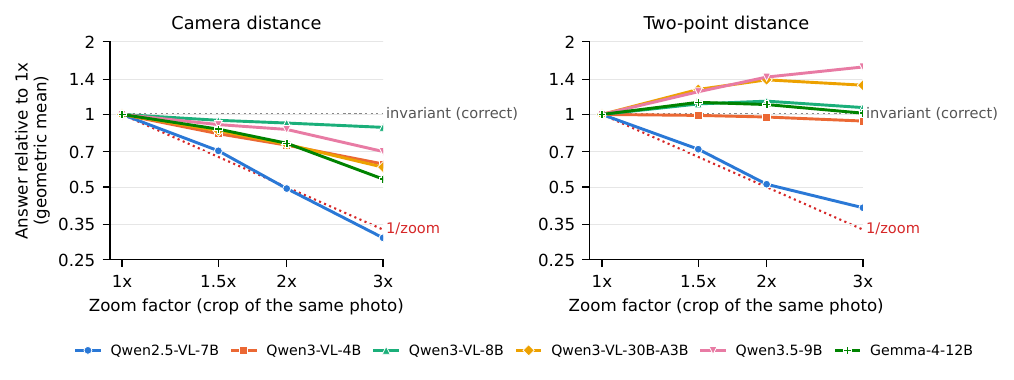}
\caption{Answers on zoomed crops relative to the answer on the full image (geometric mean over all items, both axes in log scale). A consistent model stays on the grey line at 1, and the red line $1/s$ marks answers that shrink by the zoom factor, which a closer camera predicts for the camera distance (left) and a scene scaled down as a whole for the two-point distance (right). The camera-distance answer shrinks for every model, while the two-point answer drifts up or down depending on the model.}
\label{fig:curves}
\end{figure*}

\subsection{Probe Construction}
We use the 654 test images of NYUv2 \cite{nyu} with their metric depth maps, cut to the evaluation crop commonly used since \citet{eigen}, which removes the white border and leaves $W \times H = 560 \times 426$ pixels with a horizontal field of view of $57^\circ$. In each image we sample up to eight points at random from a grid with 6-pixel spacing. A point is kept only if the standard deviation of the depth in a $13 \times 13$ patch around it is below 2\% of its mean, to ensure that the point lies on a locally smooth surface, if its depth differs by a factor of at least 1.12 from every kept point, and if every pair of kept points has the same order in depth and in camera distance. 
For computational reasons, we use every second test image (\nImg{} images).
In each image, the first four points form the items of the camera-distance question (\nPts{} points), and up to three pairs whose two points fit together into the window of the 3$\times$ crop form the items of the two pair questions (\nPairs{} pairs). The two points of a pair are between \pairMinPx{} and \pairMaxPx{} pixels apart (median \pairMedPx). The ground truth is computed from the depth maps and the NYUv2 camera intrinsic parameters. Note that we use the depth maps only to \textit{select the points} and to \textit{compute the accuracy}. The \textit{zoom elasticity} and the \textit{zoom ratio} use only the answers of the model.

\begin{figure}[t]
\centering
\includegraphics[width=0.95\columnwidth]{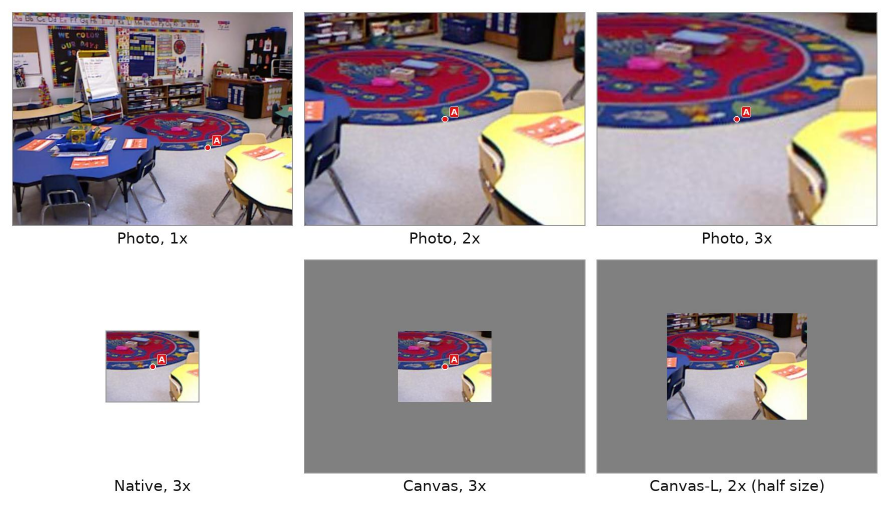}
\caption{The views of one item. The image views are the zoom test itself. The native view keeps the focal length of the original camera, the canvas also restores its field of view, and Canvas-L restores the field of view at the resolution of the zoomed image (shown here at half its size).}
\label{fig:views}
\end{figure}

\subsection{Views}
For a zoom factor $s$, the window has size $W/s \times H/s$, is centered on the point (or on the midpoint of the pair), and is shifted inward where it would leave the image.
This shifts the principal point of the crop, but the true distances stay the same, as they depend only on the camera position and the 3D points. The shift also does not cause the drift. For the 144 points whose 3$\times$ window still contains the principal point, the mean $\bcam$ is $-0.47$, and $-0.49$ for the other points.
We render the following views of each item (Figure~\ref{fig:views}), twelve in total, and we always draw the annotation labels after the geometric transformation, as a red dot with a white ring and a red tag with a white letter of fixed pixel size.
\begin{itemize}
\item \emph{image} ($s \in \{1, 1.5, 2, 3\}$). The window enlarged to $560 \times 426$ pixels with bicubic interpolation, i.e., the zoomed image with focal length $sf$. The case $s = 1$ is the full image.
\item \emph{Text} ($s \in \{1, 2, 3\}$). The image together with the sentence \textit{``The photo was taken with a camera whose horizontal field of view is $\phi$ degrees.''} before the question, where $\phi$ is the zoomed field of view (for a centered window).
\item \emph{Native} ($s \in \{2, 3\}$). The window at its own resolution of $560/s \times 426/s$ pixels. This keeps the same focal length $f$ in pixels for all views, the idea behind the unified-focal resizing of DepthLM \cite{depthlm}, but shows a smaller image.
\item \emph{Canvas} ($s \in \{2, 3\}$). The native window in the center of a grey $560 \times 426$ canvas, which keeps the original focal length and also restores the original field of view, apart from a shift of the principal point, i.e., it re-renders the crop in a canonical camera \cite{metric3d}.
\item \emph{Canvas-L} ($s = 2$). The image in the center of a grey canvas that is $s$ times larger, which restores the original field of view at the full resolution of the zoomed image.
\end{itemize}

\subsection{Prompt Questions and Answer Metrics}
We ask one question per point and two per pair. The \textbf{camera-distance} question reads \textit{``A point is marked with the red label A in the image. How far is point A from the camera in meters?''}, the \textbf{two-point distance} question asks \textit{``What is the straight-line 3D distance between point A and point B in meters?''}, and both end with \textit{``Please answer the question using a single number.''} The ordinal relative-depth question asks \textit{``Which point is closer to the camera? Answer with the letter A or B only.''},
is scored by comparing the logits of the two letters (A and B),
counting a tie as half right.
The letter A is assigned to one of the two points at random (for annotation), so that a preference for either letter does not impact the evaluation.
Metric answers are decoded greedily (at most 12 tokens), and the first positive number is parsed as the estimate.

For the metric questions, we report the Spearman correlation $\rho$ between the answers on the full images and the ground truth, the accuracy $\delta_{1.25}$ \cite{eigen}, i.e., the share of answers within a factor (in ratio) of 1.25 of the truth and the zoom ratio, i.e., the geometric mean of $a_i(s)/a_i(1)$ over all items with log ratios clipped at a factor of 8. Since the VLMs differ strongly in their global bias in scale (Qwen3-VL-8B, for instance, answers around half the true camera distance), we compute $\delta_{1.25}$ after multiplying all answers of a model by one constant, namely the median ratio between truth and answer on the full images. This constant is fitted once per model and question and kept fixed for all views, which removes the global scale bias without hiding zoom-dependent drift.
If we fit this constant on the other half of the test images instead, every $\delta_{1.25}$ in Table~\ref{tab:main} changes by at most 0.8 points.
An answer without a number counts as wrong in $\delta_{1.25}$, and the zoom ratio and $\beta$ use the items with a number at both zoom factors.

\section{Experiments and Results}

\subsection{Models and Implementation Details}
We evaluate six instruction-tuned open VLMs from two families, namely Qwen2.5-VL-7B \cite{qwen25vl}, Qwen3-VL-4B, Qwen3-VL-8B and Qwen3-VL-30B-A3B \cite{qwen3vl}, Qwen3.5-9B \cite{qwen35} and Gemma-4-12B \cite{gemma4}. All models run in bfloat16 through the Hugging Face transformers library \cite{transformers}, with their default image processing and without thinking mode. The Qwen models encode every view at its input resolution, so the full image and a 3$\times$ zoomed image cost the same number of visual tokens, and Gemma-4-12B resizes each view to a budget of 280 visual tokens.
Gemma-4-12B often produced explanations instead of answers, so we append \textit{``Do not explain.''} to its metric prompts. Four of the models answer with a number in more than 99\% of the metric queries, while Qwen3-VL-30B-A3B (\validQwenThreeThirty\%) and Gemma-4-12B (\validGemma\%) occasionally decline or begin a derivation instead, the former almost only when the prompt states the field of view and the latter also on strongly zoomed views. Each VLM answers \nQueries{} queries.

\begin{table*}[t]
\centering
\small
\setlength{\tabcolsep}{3.7pt}
\begin{tabular}{l ccccc ccccc cc}
\toprule
& \multicolumn{5}{c}{Camera distance} & \multicolumn{5}{c}{Two-point distance} & \multicolumn{2}{c}{Ordinal question} \\
\cmidrule(lr){2-6}\cmidrule(lr){7-11}\cmidrule(lr){12-13}
Model & $\rho$ & $\delta_{1.25}$ 1$\times$ & $\delta_{1.25}$ 3$\times$ & Ratio 3$\times$ & $\bcam$ & $\rho$ & $\delta_{1.25}$ 1$\times$ & $\delta_{1.25}$ 3$\times$ & Ratio 3$\times$ & $\blen$ & Acc 1$\times$ & Acc 3$\times$ \\
\midrule
\inputrows tables/main_rows.tex
\bottomrule
\end{tabular}
\caption{The zoom test on \nImg{} NYUv2 test images. $\rho$ is the Spearman correlation with the truth on the full image, $\delta_{1.25}$ the share of answers within a factor of 1.25 of the truth (\%) after one global scale per model fitted on the full images, Ratio 3$\times$ the geometric mean of the answer on the 3$\times$ zoomed image over the answer on the full image (1.00 for a consistent model), and $\beta$ the zoom elasticity of Eq.~\ref{eq:beta}. The last two columns give the accuracy (\%) of the ordinal question.}
\label{tab:main}
\end{table*}

\subsection{Drift of Metric Answers}
\begin{figure}[t]
\centering
\includegraphics[width=0.90\columnwidth]{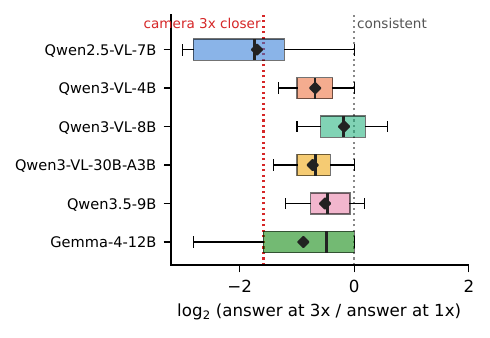}
\caption{Per-item change of the camera-distance answer between the full image and the 3$\times$ zoomed image (log ratios clipped at a factor of 8). Boxes show the quartiles, whiskers the 10th and 90th percentiles, and diamonds the mean. A consistent model is centered on the grey line, and a model whose answers shrink by the zoom factor on the red line.}
\label{fig:dist}
\end{figure}

Table~\ref{tab:main} and Figure~\ref{fig:curves} summarize the zoom test. On the full images, all VLMs rank the camera distances reasonably well ($\rho$ between \rhoCamQwenTwoFive{} and \rhoCamQwenThreeThirty), and after a global rescaling between \accCamQwenTwoFiveOne\% and \accCamQwenThreeFiveOne\% of their answers fall within a factor of 1.25 of the truth. However, as soon as the image is zoomed, the answers shrink. At 3$\times$ zoom the camera-distance answer falls to \ratCamQwenTwoFiveThree{} of the full-image answer for Qwen2.5-VL-7B and to \ratCamGemmaThree{} for Gemma-4-12B, and even the mildest model, Qwen3-VL-8B, reports \ratCamQwenThreeEightThree{} of its earlier distance. The elasticities $\bcam$ range from \bCamMax{} to \bCamMin{}, the latter for Qwen2.5-VL-7B, whose answers shrink almost exactly in proportion to the zoom. Consequently, the accuracy at 3$\times$ drops sharply, e.g., from \accCamQwenThreeFourOne\% to \accCamQwenThreeFourThree\% for Qwen3-VL-4B and from \accCamQwenThreeFiveOne\% to \accCamQwenThreeFiveThree\% for Qwen3.5-9B. The drift also depends on the distance. Splitting the points into terciles of their camera distance (near: below \terLow{} m, far: above \terHigh{} m), the Qwen3 models drift more for far points (e.g., $\bcam$ of \bCamNearQwenThreeFive{} for near and \bCamFarQwenThreeFive{} for far points for Qwen3.5-9B), whereas Qwen2.5-VL-7B and Gemma-4-12B drift most for near points, whose crops show little more than a surface. Figure~\ref{fig:dist} shows that the drift is not caused by a few extreme answers. At 3$\times$ zoom, between \shrinkMin\% and \shrinkMax\% of the camera-distance answers shrink, depending on the model, and the median change of every model except Qwen3-VL-8B lies clearly below zero.

In contrast to the metric answers, the ordinal answers change marginally on average. Averaged over the six VLMs, the accuracy of the ordinal relative-depth question changes from \ordOneMean\% on the full images to \ordThreeMean\% on the 3$\times$ zoomed images, which is expected, since scaling both points of a pair by the same factor does not change their order.
However, single answers still change, and a pair gets the same ordinal answer at 1$\times$ and 3$\times$ for only 78 to 86\% of the pairs.
The ordering within a crop is thus about as accurate as on the full image, and the inconsistency lies mainly in the metric scale assigned to it.
However, since every crop receives its own scale, the zoom harms comparisons across crops.
We also rank the camera distances of all points by each point's answer on its own 3$\times$ zoomed image, which, unlike the relative-depth question, compares points across different crops. The Spearman correlation with the truth drops for \nRhoDropCam{} of the six VLMs (mean \rhoCamMeanOne{} on the full images and \rhoCamMeanThree{} on the zoomed images), although each crop shows its point magnified. Since each crop receives its own metric scale, answers from different crops are less comparable.

\begin{figure}[t]
\centering
\includegraphics[width=0.80\columnwidth]{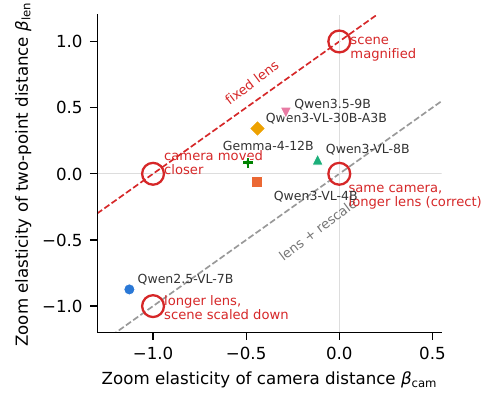}
\caption{Which explanation of the zoomed view does each model adopt? Each marker shows the elasticity of the camera distance ($\bcam$) and of the two-point distance ($\blen$). The \textcolor{red}{red} dashed line holds all explanations with a fixed focal length ($\blen = \bcam + 1$), the \textcolor{gray}{grey} one all explanations that attribute the zoom to the focal length but change the overall scale ($\blen = \bcam$), and the red circles mark four simple cases, of which only the \textbf{origin} is correct. All models lie between the two lines.}
\label{fig:map}
\end{figure}

\subsection{Implied Interpretation of the Zoom}
The joint behaviour of $\bcam$ and $\blen$ reveals the interpretation of the zoom implied by a model's answers.
Figure~\ref{fig:map} places every model in the plane of $(\bcam, \blen)$. All models lie between the line of explanations with a fixed focal length and the line of explanations that attribute the zoom to the focal length, but their positions differ substantially.
Qwen3.5-9B and Qwen3-VL-30B-A3B attribute only about a quarter of the zoom to the focal length ($\alpha$ of \lensQwenThreeFive{} and \lensQwenThreeThirty) and explain the rest as a mix of a closer camera and a larger scene, so they report shorter camera distances but longer two-point distances ($\blen$ of \bLenQwenThreeFive{} and \bLenQwenThreeThirty). Gemma-4-12B lies in between ($\alpha = \lensGemma$). Qwen2.5-VL-7B, Qwen3-VL-4B and Qwen3-VL-8B attribute most of the zoom to the focal length ($\alpha$ between \lensQwenThreeFour{} and \lensQwenThreeEight), but they still change the overall scale, most strongly Qwen2.5-VL-7B, which shrinks both kinds of distance ($\blen = \bLenQwenTwoFive$) as if the whole scene were scaled down.
Each of these interpretations could fit a single image on its own, but not the full image and its crop together, since they show the same scene, which has one size, from the same camera position.

\begin{table*}[t]
\centering
\small
\setlength{\tabcolsep}{5pt}
\begin{tabular}{l cccc cccc}
\toprule
& \multicolumn{4}{c}{Camera distance} & \multicolumn{4}{c}{Two-point distance} \\
\cmidrule(lr){2-5}\cmidrule(lr){6-9}
& \multicolumn{2}{c}{2$\times$} & \multicolumn{2}{c}{3$\times$} & \multicolumn{2}{c}{2$\times$} & \multicolumn{2}{c}{3$\times$} \\
View or remedy & Ratio & $\delta_{1.25}$ & Ratio & $\delta_{1.25}$ & Ratio & $\delta_{1.25}$ & Ratio & $\delta_{1.25}$ \\
\midrule
\inputrows tables/remedy_rows.tex
\bottomrule
\end{tabular}
\caption{Remedies, averaged over the six VLMs (geometric mean for the ratio, arithmetic mean for $\delta_{1.25}$ in \%). On the full images the same models reach \remPhotoCamOneAcc\% (camera distance) and \remPhotoLenOneAcc\% (two-point distance), and a consistent model has a ratio of 1.00. Answer rescaling multiplies the answer on the zoomed image by $s^{-\hat\beta}$, where $s$ is the known zoom factor and $\hat\beta$ the elasticity of the model measured on the other half of the test images.}
\label{tab:remedy}
\end{table*}

\subsection{Camera Information}
Since a zoomed image carries little explicit information about the camera intrinsics, we test whether VLMs can exploit such information when provided (Table~\ref{tab:remedy}, per model in Table~\ref{tab:models}).

\smallskip
\noindent
\textbf{Camera information in the prompt.}
Stating the true field of view in the prompt does not remove the drift and lowers the average accuracy. On the 3$\times$ zoomed images, the camera-distance answer still reaches only \remTextCamThreeRatio{} of the full-image answer (\remPhotoCamThreeRatio{} without the sentence), and the accuracy falls from \remPhotoCamThreeAcc\% to \remTextCamThreeAcc\%, partly because two models stop answering with a single number. Qwen3-VL-30B-A3B starts a derivation that does not reach a number within the 12-token limit (\validTextThreeQwenThreeThirty\% numeric answers), and Gemma-4-12B mostly declines to answer (\validTextThreeGemma\% numeric answers). Only Qwen3-VL-30B-A3B is affected by the token limit, since Gemma-4-12B replies that it cannot answer. For the other four models, which always give a number, the ratio at 3$\times$ changes from 0.59 to 0.65 and the accuracy from 24.7\% to 21.7\%. Also, no answer includes the stated angle in the prompt. Moreover, the sentence lowers the accuracy of the ordinal question even on the full images, from \ordOneMean\% to \ordTextMean\% on average, with the largest drop for Gemma-4-12B (\ordGemmaOne\% to \ordTextGemma\%).
The models are sensitive to the stated field of view but fail to translate it into the appropriate correction.

\smallskip
\noindent
\textbf{Camera information in the pixels.}
The native view keeps one pixel focal length for all views, as the input normalization of DepthLM \cite{depthlm} does, but
increases the drift (ratio \remNativeCamThreeRatio{} at 3$\times$), presumably because the low-resolution crop resembles a close-up.
The canvas, which also restores the original field of view, helps a little (at 3$\times$, ratio \remCanvasCamThreeRatio{} and \remCanvasCamThreeAcc\% against \remPhotoCamThreeRatio{} and \remPhotoCamThreeAcc\% for the zoomed image, and \remCanvasCamTwoAcc\% against \remPhotoCamTwoAcc\% at 2$\times$), and Canvas-L at 2$\times$ gives the same gain (\remCanvasLCamTwoAcc\%). However, the answers on the canvases remain far less accurate than those on the full images.
This suggests that the models infer distance from the visible scene extent rather than from the angular size of objects.
The averages also hide large differences between models (Table~\ref{tab:models}).

\smallskip
\noindent
\textbf{Camera information outside the model.}
Because the drift is systematic, it can be partly corrected post hoc by \textbf{rescaling} the answers by $s^{-\hat\beta}$, with known zoom factor ($s$) and the elasticity ($\hat\beta$) measured on the other half of the test images. At 3$\times$, this recovers about half of the lost accuracy for the camera distance (\remPhotoCamThreeAcc\% to \remCorrKnownCamThreeAcc\%) and brings the two-point distance close to its accuracy on the full images (Appendix~\ref{app:correction}).

\subsection{Explicit Reasoning}
Explicit reasoning could plausibly improve consistency, since humans use familiar size as a distance cue, but neither a thinking model nor a prompt that asks for a reference object of known size gives answers that are both accurate and consistent (Appendix~\ref{app:think}). Thinking makes the drift stronger and lowers the accuracy at 3$\times$ from \rsAccThreeQwenThreeEightDirect\% to \rsAccThreeThink\%, while the reference-object prompt lowers the accuracy on the full photos for all three models tested.

\begin{table}[tb]
\centering
\small
\setlength{\tabcolsep}{2.3pt}
\begin{tabular}{l c ccccc}
\toprule
& 1$\times$ & \multicolumn{5}{c}{3$\times$} \\
\cmidrule(lr){2-2}\cmidrule(lr){3-7}
Model & image & image & Text & Native & Canvas & Resc. \\
\midrule
\inputrows tables/remedy_models_rows.tex
\bottomrule
\end{tabular}
\caption{Per-model accuracy $\delta_{1.25}$ (\%) for the camera distance on the full image and on the 3$\times$ views. Resc.\ denotes answer rescaling with the known zoom factor.}
\label{tab:models}
\end{table}

\subsection{Zoom Self-Distillation}
\label{sec:zd}
Since the zoom test needs no labels, the same idea can also train a model. We take \zdNimg{} images from the NYUv2 training scenes, which \textbf{do not} appear in our test images, mark points with the same rule as in our probe, and ask the model the two metric questions on each full image. We then fine-tune the model with LoRA \cite{lora} (rank 16, on the language model only) so that it gives this same answer on an enlarged crop around the points, with a random zoom factor between 1.25 and 3.25, and on the full image itself. The targets are the model's own answers, so no distance or camera labels are used as targets (we use the depth maps only to select the points, as in the probe), and the zoom scale factor is not given to the model at test time. We train for 110 steps with a batch size of 8 on one GPU, which takes about six minutes, and evaluate on the test images exactly as before.

As Table~\ref{tab:zd} shows, this brief fine-tuning removes most of the drift.
For Qwen3-VL-4B, $\bcam$ moves from \zdBaseBcamQwenThreeFour{} to \zdZDBcamQwenThreeFour{}, and the accuracy at 3$\times$ rises from \zdBaseCamThreeQwenThreeFour\% to \zdZDCamThreeQwenThreeFour\%, close to rescaling with the known zoom factor (\zdBaseResThreeQwenThreeFour\%).
Qwen3.5-9B and Qwen3-VL-30B-A3B behave similarly, and Qwen3-VL-8B, which drifts least, changes little. These four models keep their $\rho$ at 3$\times$, and they are more accurate than a constant answer (35.6\%).
For Qwen2.5-VL-7B and Gemma-4-12B, the drift also goes away, but mainly because their answers become less varied. Their $\rho$ at 3$\times$ drops from 0.57 to 0.45 and from 0.67 to 0.23, and their accuracy at 3$\times$ (\zdZDCamThreeQwenTwoFive\% and \zdZDCamThreeGemma\%) is close to that of the constant answer or lower. We found that their full-image answers, which are the targets, already repeat one number for 35\% and 55\% of the points, against 10 to 28\% for the other four models.
After the fine-tuning, $\bcam$ lies between \zdBcamZDMin{} and \zdBcamZDMax{} for all six models. The accuracy on the full images rises for Qwen2.5-VL-7B and Qwen3-VL-4B, stays the same for Qwen3-VL-8B and drops by 2 to 4 points for the other three models, and the ordinal answers stay about the same.
For the two-point distance, the mean accuracy at 3$\times$ rises from \zdMeanBaseLenThree\% to \zdMeanZDLenThree\%, against 25.0\% for a constant answer.
The gain also carries over to the native and canvas views, which the models never saw in training, e.g., at 3$\times$ the native view of Qwen3-VL-4B goes from \zdBaseNatThreeQwenThreeFour\% to \zdZDNatThreeQwenThreeFour\%.
Since the native view contains no interpolation blur, the improvement cannot be explained by blur detection alone.

\begin{table}[t]
\centering
\footnotesize
\setlength{\tabcolsep}{1.2pt}
\resizebox{\columnwidth}{!}{%
\begin{tabular}{l cc cc ccc cc}
\toprule
& \multicolumn{2}{c}{$\bcam$} & \multicolumn{2}{c}{$\delta_{1.25}$ 1$\times$} & \multicolumn{3}{c}{$\delta_{1.25}$ 3$\times$} & \multicolumn{2}{c}{\rev{$\rho$ 3$\times$}} \\
\cmidrule(lr){2-3}\cmidrule(lr){4-5}\cmidrule(lr){6-8}\cmidrule(lr){9-10}
Model & Base & SD & Base & SD & Base & Resc.$^\dagger$ & SD & \rev{Base} & \rev{SD} \\
\midrule
\inputrows tables/zd_rows.tex
\bottomrule
\end{tabular}}
\caption{Zoom self-distillation (SD) for the camera distance: zoom elasticity $\bcam$ and accuracy $\delta_{1.25}$ (\%) on the full image (1$\times$) and the 3$\times$ zoomed image, for the original model (Base), answer rescaling (Resc.) and the fine-tuned model (SD).
$\rho$ 3$\times$ is the Spearman correlation with the truth at 3$\times$, and the constant answer gives the median true distance for every point.
$^\dagger$Rescaling needs the zoom factor at test time, while the fine-tuned model does not. 
}
\label{tab:zd}
\end{table}

\section{Discussion}

Our results suggest that current VLMs infer metric scale from image content and framing rather than from an explicit camera model.
This makes the answers depend on how an image was framed. Consequently, images from a telephoto camera on a robot, cropped screenshots and digitally zoomed images may yield systematically biased distance estimates.
A crop also removes context, so a model may be less sure. However, if less context were the only reason, the answers would move toward a typical distance. Instead, the answers for the nearest third of the points, which lie below this distance, also shrink ($\bcam$ between \bCamNearQwenTwoFive{} and \bCamNearQwenThreeEight).
The ordinal relative-depth answers, in contrast, are more stable, so downstream systems should rely on VLM depth orderings rather than on their metric estimates.
Metric benchmarks with images from different cameras mix this effect into their scores, so they should also report sensitivity to the scale-focal ambiguity, e.g., the zoom elasticity $\beta$.
Our self-distillation shows that the drift is not inherent to the models. Crops of training images provide consistency targets at no annotation cost, and a few minutes of training reduce the drift for most models. DepthLM \cite{depthlm} and Puffin \cite{puffin} train camera-aware models with labels, and the zoom test offers a cheap check for such models.

\smallskip
\noindent
\textbf{Limitations.}
Our study covers indoor NYUv2 images and six open models, five of them from the Qwen family. We simulate zoom with enlarged crops, whose blur the fine-tuned models may partly use as a cue, and we test fine-tuning only on the camera and zoom range used in training (Appendix~\ref{app:limitations}).

\section{Conclusion}

In this work, we introduced \textit{the zoom test}, which compares the metric answers of a VLM on an image and on enlarged crops of it,
for which the ground-truth distances are invariant by construction.
We found that six open VLMs all report shorter camera distances on zoomed images, that the accuracy of their ordinal answers stays similar, and that the models explain the zoomed view in different ways. A stated field of view, a canvas view and explicit reasoning do not remove the drift, while a short fine-tuning on the model's own full-image answers removes most of it for four of the six models without distance labels. Future work will extend both to outdoor scenes and real telephoto images.

\newpage

\bibliography{refs}

\clearpage
\appendix

\twocolumn[
  \begin{center}
    {\LARGE\bfseries Appendix\par}
  \end{center}
  \vspace{1em}
]

\section{Camera Information (Outside the Model)}
\label{app:correction}
Because the drift is systematic, it can be partly corrected post hoc.
We multiply the answer on a zoomed image by $s^{-\hat\beta}$, where $s$ is the known zoom factor relative to the full image and $\hat\beta$ the elasticity of the model measured on the other half of the images (a two-fold split by image). This brings the mean ratio at 3$\times$ to \remCorrKnownCamThreeRatio{} and the accuracy from \remPhotoCamThreeAcc\% to \remCorrKnownCamThreeAcc\%, which recovers about half of the accuracy lost to the zoom. The remaining gap comes from the spread of the per-item changes in Figure~\ref{fig:dist}, which one factor cannot repair. For the two-point distance, whose average drift is small, the rescaling brings the accuracy at 3$\times$ from \remPhotoLenThreeAcc\% to \remCorrKnownLenThreeAcc\%, close to the \remPhotoLenOneAcc\% on the full images. In practice, the zoom factor follows from the focal lengths stored with an image, but $\hat\beta$ must be calibrated for every model.

\section{Explicit Reasoning}
\label{app:think}
Humans use familiar size as a distance cue, so explicit reasoning could plausibly improve consistency.
On every fourth image, for the camera distance at 1$\times$, 2$\times$ and 3$\times$, we run Qwen3-VL-8B-Thinking \cite{qwen3vl} with a chain-of-thought of up to 1,536 tokens, and, in the spirit of Q-Spatial \cite{qspatial}, we ask Qwen2.5-VL-7B, Qwen3-VL-8B and Qwen3.5-9B to name an object near the point, state its typical size and use it as a reference (up to 1,024 tokens, final number after ``Answer:''). Table~\ref{tab:reason} shows that neither gives answers that are both accurate and consistent. Thinking makes the drift stronger ($\bcam$ of \rsBetaQwenThreeEightDirect{} without and \rsBetaThink{} with thinking) and lowers the accuracy at 3$\times$ from \rsAccThreeQwenThreeEightDirect\% to \rsAccThreeThink\%, and its chains of thought infer the distance from the type of view, e.g., a close-up of a sink suggests about one meter. The reference-object prompt lowers the accuracy on the full photos for all three models. It reduces the drift of Qwen2.5-VL-7B only because its answers stop following the true distances ($\rho = \rsRhoQwenTwoFiveRef$), leaves that of Qwen3.5-9B about unchanged, and increases the drift of Qwen3-VL-8B ($\bcam = \rsBetaQwenThreeEightRef$), which often answers ``unknown'' (\rsValidQwenThreeEightRef\% numeric answers at 3$\times$). This is expected, since the known size of an object fixes its distance only when the focal length is known, and on a zoomed crop the model implicitly assumes the original one.

\begin{table}[h]
\centering
\small
\setlength{\tabcolsep}{4pt}
\begin{tabular}{l ccccc}
\toprule
& & \multicolumn{2}{c}{$\delta_{1.25}$} & Ratio & \\
\cmidrule(lr){3-4}
Model and prompt & $\rho$ & 1$\times$ & 3$\times$ & 3$\times$ & $\bcam$ \\
\midrule
\inputrows tables/reason_rows.tex 
\bottomrule
\end{tabular}
\caption{Reasoning and the zoom test on every fourth image (\reasonImg{} images) for the camera distance. Columns as in Table~\ref{tab:main}, with $\bcam$ measured at 2$\times$ and 3$\times$.}
\label{tab:reason}
\end{table}

\section{Limitations} 
\label{app:limitations}
Our probe uses indoor NYUv2 images and labeled points rather than named objects, and we test open models only. An enlarged crop is blurrier than an image taken with a real camera with longer focal length, so the test includes the effect of this blur, and the fine-tuned models may partly use it as a cue for the zoom.
We fine-tune all six models on only one dataset, and we test them with the same camera and zoom range as in training.
We do not use real telephoto images.
Five of the six models are from the Qwen family, and we do not test models trained for spatial reasoning, e.g., SpatialRGPT \cite{spatialrgpt}. 
The 12-token limit cuts off the answers of Qwen3-VL-30B-A3B in the Text view. We also do not compare self-distillation with fine-tuning on ground-truth distances, and less drift does not necessarily mean better geometric reasoning.

\end{document}